\documentclass{article}

\usepackage{arxiv}

\usepackage[utf8]{inputenc}
\usepackage[T1]{fontenc}
\usepackage{amsmath}
\usepackage{amssymb}
\usepackage{bbm}
\usepackage{graphicx}
\usepackage{booktabs}
\usepackage{xcolor}
\usepackage{url}
\usepackage[round]{natbib}       
\usepackage[ruled]{algorithm2e}  
\usepackage{microtype}
\usepackage{hyperref}

\hypersetup{
  colorlinks=true,
  linkcolor=blue!60!black,
  citecolor=blue!60!black,
  urlcolor=blue!60!black,
  pdftitle={MEATUS: Motion-compensated Ensemble Aggregation for Temporally Unified Segmentation of Purulence in Nasal Endoscopy},
  pdfauthor={Aakash Agarwal, Roger T. Neuberger, Miguel Quintanilla, Yidan Shen, Rohitaa Ravikumar, Sidhartha Byrapaneni, Linda Liu, Claire Qu, Yixuan J. Zheng, Masayoshi Takashima, Omar G. Ahmed, Renjie Hu},
  pdfkeywords={Purulence segmentation, training-free refinement, motion compensation, optical flow, endoscopic video}
}

\renewcommand{\cite}{\citep}

\newcommand{\method}[1]{MEATUS}

\makeatletter
\providecommand{\floatconts}[3]{%
  \def\@tempa{table}%
  \ifx\@captype\@tempa
    #2\label{#1}{\centering #3\par}%
  \else
    {\centering #3\par}#2\label{#1}%
  \fi}
\makeatother

\renewcommand{\shorttitle}{MEATUS: Temporally Unified Purulence Segmentation}

\title{MEATUS: Motion-compensated Ensemble Aggregation for Temporally Unified Segmentation of Purulence in Nasal Endoscopy}

\author{%
  \begin{tabular}{@{}c@{}}
    Aakash Agarwal$^{1,*}$ \quad
    Roger T. Neuberger$^{2,*}$ \quad
    Miguel Quintanilla$^{2}$ \quad
    Yidan Shen$^{1}$ \\
    Rohitaa Ravikumar$^{2}$ \quad
    Sidhartha Byrapaneni$^{3}$ \quad
    Linda Liu$^{4}$ \quad
    Claire Qu$^{4}$ \\
    Yixuan J. Zheng$^{2}$ \quad
    Masayoshi Takashima$^{2}$ \quad
    Omar G. Ahmed$^{2}$ \quad
    Renjie Hu$^{5}$
  \end{tabular}\\[1.2em]
  \small
  \begin{tabular}{@{}c@{}}
    $^{1}$Department of Electrical and Computer Engineering,
      University of Houston, Houston, Texas, USA\\
    $^{2}$Department of Otolaryngology -- Head and Neck Surgery,
      Houston Methodist Hospital, Houston, Texas, USA\\
    $^{3}$Texas A\&M University Naresh K. Vashisht College of Medicine,
      Bryan, Texas, USA\\
    $^{4}$Baylor College of Medicine, Houston, Texas, USA\\
    $^{5}$Department of Information Science Technology,
      University of Houston, Houston, Texas, USA\\[0.6em]
    $^{*}$These authors contributed equally.
  \end{tabular}
}

\begin{document}

\maketitle

\begin{abstract}
Chronic rhinosinusitis (CRS) is a common inflammatory disorder of the
nose and paranasal sinuses that substantially reduces quality of life.
Nasal endoscopy allows clinicians to inspect the sinus drainage pathways
for purulence, a visible sign of inflammation that can help assess a
suspected CRS exacerbation. Identifying subtle purulence depends on the clinician's interpretation but specialist expertise is not always available in every clinical setting. Previous studies have used machine learning to automatically detect sinusitis-related findings and segment mucus in nasal endoscopy images. However, these methods analyse each frame independently and may miss subtle purulence that is more clearly visible in a neighbouring frame.
While neighbouring frames can provide clearer views of purulence, clinical endoscopy datasets typically provide pixel-level annotations only on sparse keyframes, as dense frame-by-frame labelling is prohibitively costly. Without dense temporal supervision to train multi-frame models, we propose \method{}, a training-free \textbf{M}otion-compensated \textbf{E}nsemble \textbf{A}ggregation for \textbf{T}emporally \textbf{U}nified \textbf{S}egmentation of Purulence in Nasal Endoscopy that leverages unlabelled neighbouring frames at inference time to refine target-frame predictions.
First, to estimate where purulence may be present in each view, we apply a segmenter trained on annotated keyframes to the target frame and its neighbours, generating a pixel-wise probability map for each frame. Next, to account for endoscope motion, we use dense optical flow to align the neighbouring maps with the target frame before aggregating them. This helps in detecting purulence that is difficult to see in the target frame but more visible in a neighbouring frame. Finally, to suppress transient false detections that remain after fusion, we apply a region-level temporal consensus filter that removes candidate regions with insufficient support from neighbouring frames. We evaluate \method{} with two frame-level segmentation backbones, U-Net and Swin-T. Across both backbones, \method{} yields an average relative increase of 5.6\% in Dice and an average reduction of 32.0\% in false alarms per minute on control videos.
\end{abstract}


\section{Introduction}
\label{sec:introduction}
Chronic rhinosinusitis (CRS) is a heterogeneous inflammatory condition of the nasal cavity and paranasal sinuses~\cite{crs1,crs2}. It affects approximately 11-12\% of the US population~\cite{population} and substantially reduces health-related quality of life. The burden of CRS extends beyond its effects on individual patients to the healthcare system and the workforce. A systematic review estimated that direct healthcare costs and productivity losses attributable to CRS totalled approximately \$22 billion annually in the United States~\cite{crscost2}.

Nasal endoscopy uses a thin scope to visualise the nasal cavity and sinus drainage pathways. In patients with suspected CRS, endoscopy helps in establishing whether symptoms are accompanied by visible signs of inflammation, such as oedema, nasal polyps, or purulent drainage~\cite{crs2}. Purulence draining from a sinus provides visual evidence of local inflammation that can support the assessment of a suspected exacerbation of CRS~\cite{crs1,crs2}. However, these assessments of the nasal endoscopic findings can vary among observers~\cite{observer1,observer2}. Trained rhinologists can interpret nasal endoscopy findings in real time, but access to this expertise varies across clinical settings~\cite{diff_settings}.
To address this gap, an automated system could assist clinicians in reviewing endoscopy videos by flagging frames that may show purulence and outlining the suspected regions for closer inspection.

Prior studies have applied machine learning to identify visual signs of sinusitis and segment mucus in individual nasal endoscopy images~\cite{related1, related2, related3, related4, related5}. These studies establish the feasibility of extracting clinically
relevant findings from endoscopic images. However, these methods analyse each frame in isolation, potentially overlooking temporal information that could help identify subtle purulence regions. This temporal information is particularly useful when the visibility of purulence changes with the viewing angle. As the endoscope moves, a region that is difficult to discern in one frame may come into clearer view in the next. Analysing neighbouring frames together can therefore help detect subtle purulence and check whether a suspected finding is also visible in another view of the same tissue.

However, utilizing this temporal information to segment purulence is challenging for three main reasons.
First, supervision in clinical endoscopy videos is inherently sparse: only selected keyframes have pixel-level annotations, as dense frame-by-frame contouring by trained clinicians is prohibitively costly. Because neighbouring frames lack ground-truth masks, supervised video segmentation or learned temporal aggregation models cannot be readily trained without dense annotations.
Second, motion of the endoscope can shift the same purulent region to different pixel locations across adjacent frames. Without spatial alignment, combining predictions across different frames can blur the region's boundaries by aggregating prediction scores for purulence with those for surrounding tissue. Third, transient artefacts such as specular reflections can trigger high-confidence false detections. A strong response in a single frame can persist in the aggregated prediction even when neighbouring views provide little evidence of purulence at that site.

To address these challenges, we propose \method{}, a three-stage training-free \textbf{M}otion-compensated \textbf{E}nsemble \textbf{A}ggregation for \textbf{T}emporally \textbf{U}nified \textbf{S}egmentation of Purulence in Nasal Endoscopy. First, we apply a \emph{frame-level segmentation} model fine-tuned on annotated keyframes to generate a pixel-wise purulence probability map for the target frame and each unlabelled neighbour. Second, to account for endoscope motion, we use \emph{motion-compensated temporal fusion} to align the neighbouring probability maps with the target frame using dense optical flow and aggregate the aligned predictions. This allows a clearer view of purulence in a neighbouring frame to reinforce a weak prediction in the target frame. Finally, to reduce false detections that remain after fusion, we apply \emph{region-level temporal consensus filtering} to remove candidate regions that show little evidence of purulence at the same site across neighbouring frames.

To evaluate \method{}, we curate a clinical dataset of nasal endoscopy videos. Reflecting the sparse supervision available in practice, two rhinologists annotated purulent regions only on selected keyframes. Because false detections are a central concern, the dataset also includes control clips without visible purulence, which allow us to measure how often a model reports purulence where none is present. We evaluated \method{} with U-Net and Swin-T backbones on 142 nasal endoscopy clips from 86 patients using five-fold patient-level cross-validation. Across the two models, \method{} increased Dice by an average of 5.6\% relative to single-frame inference and reduced false alarms per minute on control clips by an average of 32.0\%. Pixel-level precision improved for both backbones, and region-level sensitivity increased by 2.6 percentage points for U-Net and 0.3 points for Swin-T. These findings show that unlabelled neighbouring frames can help delineate purulence and suppress false alarms without retraining the segmenter.

Our main contributions are as follows:
\begin{itemize}
  \item We propose \method{}, a training-free inference framework that leverages unlabelled neighbouring frames to refine purulence segmentation without additional annotations or retraining, combining optical-flow motion compensation with region-level temporal consensus filtering.
  \item We establish a clinical nasal endoscopy benchmark comprising 142 videos with keyframe pixel-level purulence masks and purulence-free control clips, enabling joint evaluation of segmentation accuracy and false-alarm rates in routine clinical workflows.
  \item Across five-fold patient-level cross-validation with both U-Net and Swin-T backbones, \method{} achieves an average relative Dice gain of 5.6\% and reduces control-video false alarms per minute by 32.0\% compared with single-frame inference.
\end{itemize}

\section{Related Work}
\label{sec:related_work}

\paragraph{Automated Nasal Endoscopy} Automated nasal endoscopy has been studied for anatomical landmark
recognition and real-time visual assistance~\cite{related1, related2}. Work on sinusitis decision support~\cite{related4} has combined turbinate and mucus detection to localise findings relative to the middle meatus. \citet{related3}
segmented mucus and classified its morphology in individual endoscopy images, while SUM-MucusNet focused on delineating mucus under difficult imaging conditions~\cite{related5}. These studies show that individual frames contain sufficient information to localise many endoscopic findings. With pixel-level annotations available only for selected keyframes in our dataset, we investigate whether surrounding unlabelled frames can improve purulence segmentation at test time.

\paragraph{Temporal Aggregation and Mask Propagation}
Flow-Guided Feature Aggregation uses optical flow to align features from neighbouring frames and learns how to weight them for object detection~\cite{flowguide}. In colonoscopy, SALI aligns features from adjacent frames and uses features from earlier views to segment polyps when the current view is unclear~\cite{hu2024sali}. However, both approaches rely on training to learn how to combine features across frames. \citet{li2025unsupervised} explored refinement without retraining by using SAM~2~\cite{ravi2025sam} to propagate polyp masks across frames. They used agreement between propagated masks and frame-level predictions to identify and refine low-quality segmentations. \citet{mcma} use optical flow to align a running exponential average of past features before decoding the current frame. Like these approaches, \method{} operates at inference time, but it
aligns and averages purulence probability maps from a fixed window
around the target frame and then removes candidate regions with
insufficient support across neighbouring frames.

\paragraph{Temporal Consistency in Endoscopy} Prior work in computer-aided colonoscopy used detection duration to assess and filter alerts. \citet{holzwanger2021benchmarking} showed that the number of false alerts reported depends on how long a detection must persist to count as an alert. The system evaluated by \citet{okumura2024evaluating} issued an alert only when detections
persisted across consecutive frames~\cite{okumura2024evaluating}. Our method assesses temporal consistency for each candidate purulent region. We first combine aligned predictions across frames so that weak evidence from the same tissue can accumulate. We then remove a candidate region if too few neighbouring frames indicate purulence at that location.

\section{Dataset and Annotation Protocol}
\label{sec:dataset}

To study automated purulence detection in routine clinical practice, we used nasal endoscopy videos recorded at the Houston Methodist Hospital rhinology clinic between September 25, 2025, and August 17, 2026. This retrospective cohort included 142 clips from 86 patients. Details about the dataset are presented in Table~\ref{tab:dataset}. The Houston Methodist Institutional Review Board approved the study (PRO00043121) and waived the requirement for informed consent.

\begin{table}[h]
  \centering
  \caption{Cohort characteristics by clip-level purulence status.}
  \label{tab:dataset}
  \footnotesize
  \setlength{\tabcolsep}{4pt}
  \begin{tabular}{@{}lrrr@{}}
    \toprule
                                & Purulence & Control & Total \\
    \midrule
    Patients\textsuperscript{a} & 41        & 49      & 86    \\
    Video clips                 & 55        & 87      & 142   \\
    Total duration (min)        & 10.4      & 16.5    & 26.9  \\
    Median clip duration (s)    & 8.5       & 10.8    & --    \\
    Labelled keyframes          & 2,499     & 3,988   & 6,487 \\
    Keyframes with purulence    & 1,780     & 0       & 1,780 \\
    Annotated purulent regions  & 2,280     & 0       & 2,280 \\
    \bottomrule
    \multicolumn{4}{@{}l}{\textsuperscript{a}Four patients contributed both purulent and control clips.}
  \end{tabular}
\end{table}

Videos were trimmed to include only one nasal side. Purulence was manually contoured in the Computer Vision Annotation Tool (CVAT) by four trained medical students. Annotators were not blinded to examination status. A fellowship-trained rhinologist reviewed and approved the masks. Annotators worked on nonoverlapping videos, so interrater agreement could not be assessed.

\section{\method{} Framework}
\label{sec:method}

\begin{figure}[t]
  \centering
  \includegraphics[width=\linewidth]{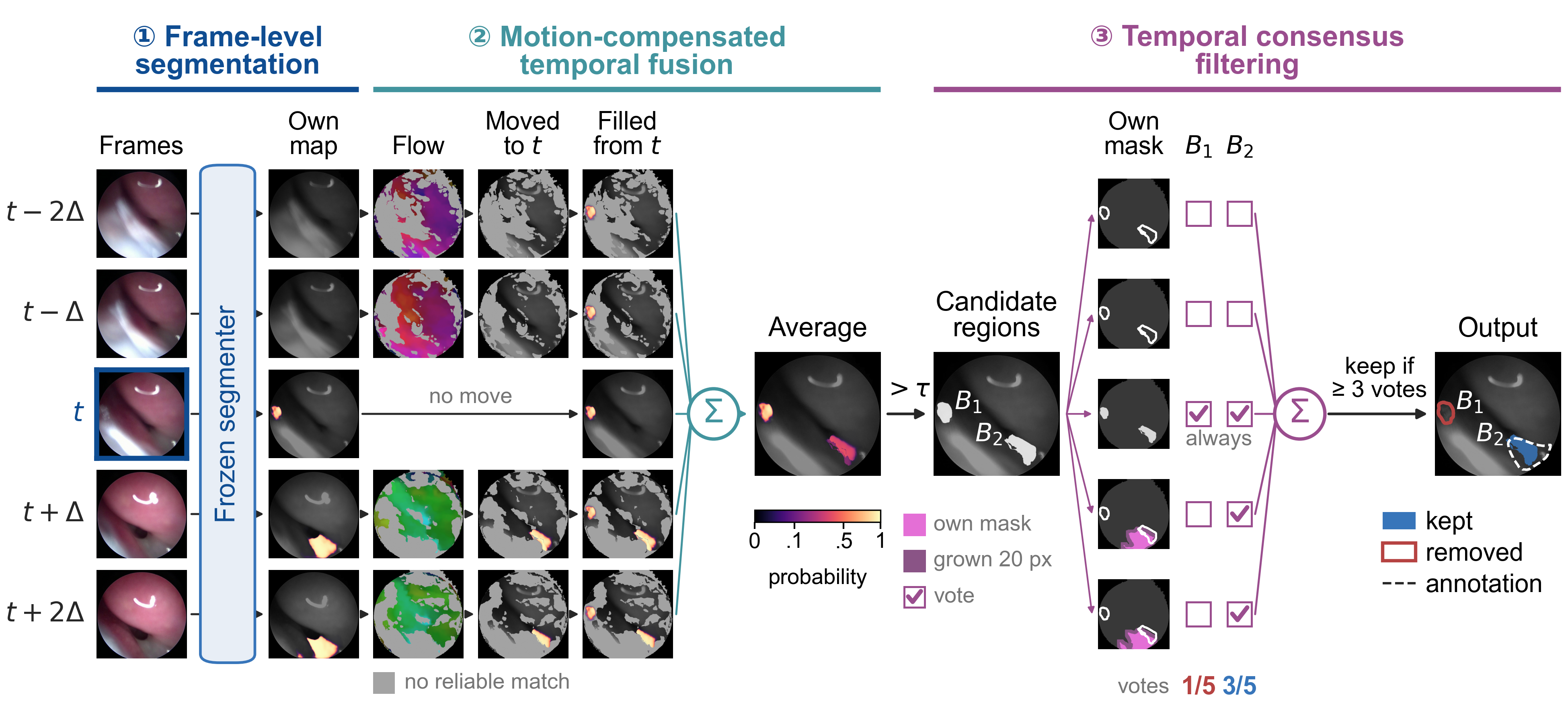}
  \caption{Overview of \method{} for purulence segmentation in nasal endoscopy. A frozen segmenter predicts purulence maps for the target frame and four neighbours. Optical flow aligns the maps before aggregating, and temporal consensus removes regions with insufficient support across frames.}
  \label{fig:pipeline}
\end{figure}

\subsection{Overview}
\label{sec:overview}

Given a target frame and its unlabelled neighbours, \method{} produces
a segmentation mask identifying suspected purulence in the target
frame. The method uses neighbouring views in two ways. A clearer view
can strengthen a weak prediction in the target frame, while a lack of
support across views can help identify a false detection. All temporal
processing takes place at inference, without additional annotations
or retraining of the segmenter.

As shown in Fig.~\ref{fig:pipeline}, \method{} proceeds in three stages.
First, for \emph{frame-level segmentation}, we apply a frozen segmenter
to each frame independently to obtain pixel-wise purulence probability
maps (Section~\ref{sec:framelevel}). Second, for \emph{motion-compensated
temporal fusion}, we use dense optical flow to align the neighbouring
maps with the target frame. We average the aligned probabilities before
thresholding, allowing weak predictions to contribute to candidate
purulent regions (Section~\ref{sec:fusion}). Finally, to remove
transient detections that survive fusion, we apply \emph{region-level
temporal consensus filtering}. We check each candidate for overlap
with nearby detections in neighbouring frames and remove regions that
fall below the minimum support threshold (Section~\ref{sec:consensus}).

\subsection{Frame-Level Purulence Segmentation}
\label{sec:framelevel}

Let $\mathcal{V}=(I_1,\ldots,I_T)$ denote a nasal endoscopy clip with
$T$ frames, where $I_t \in \mathbb{R}^{H\times W\times 3}$ is the RGB
frame at time $t$. For each target frame $I_t$, we select neighbouring
frames using a symmetric set of nonzero frame offsets $\mathcal{O}$.
For each $o\in\mathcal{O}$, the neighbour index is
$j_o=\min(T,\max(1,t+o))$, which clips out-of-range indices to the
nearest endpoint.

At inference, we apply a frozen frame-level segmenter~\cite{unet, swint} independently
to the target frame and its neighbours. For each input frame $I_i$,
the segmenter produces a probability map $P_i\in[0,1]^{H\times W}$,
where $P_i(\mathbf{x})$ is the predicted probability of purulence
at pixel $\mathbf{x}$. \method{} uses the target map $P_t$ and the
neighbouring maps $\{P_{j_o}\}_{o\in\mathcal{O}}$ as inputs to the
temporal fusion module.

\subsection{Motion-Compensated Temporal Fusion}
\label{sec:fusion}

Endoscope motion shifts the same tissue across pixel coordinates, so
aggregating probability maps directly can mix predictions from different
anatomical locations and blur small purulent regions. We align the
neighbouring maps to the target frame before averaging them. Fusing
probabilities before thresholding allows scores below the single-frame
threshold to contribute to the fused prediction.

\paragraph{Aligning neighbouring predictions.}
We use Dense Inverse Search (DIS)~\cite{dis} to estimate the dense optical flow $\mathcal{F}(I_a,I_b)$ from frame $I_a$ to frame $I_b$ that returns a two-dimensional displacement vector at each pixel of the
source frame $I_a$. The two components give the estimated horizontal
and vertical displacement, in pixels, from that location in $I_a$
to its correspondence in $I_b$. For each neighbour with $j_o\neq t$,
we estimate forward flow from the target to the neighbour and
backward flow from the neighbour to the target:
\begin{equation}
  \mathbf{f}_o=\mathcal{F}(I_t,I_{j_o}), \qquad
  \mathbf{b}_o=\mathcal{F}(I_{j_o},I_t).
  \label{eq:dense_flow}
\end{equation}
Both fields belong to $\mathbb{R}^{H\times W\times 2}$, with
$\mathbf{f}_o$ defined on the target grid and $\mathbf{b}_o$ on the
neighbouring grid. For a target pixel $\mathbf{x}$, the forward
flow gives the corresponding location $\mathbf{y}$ in the
neighbouring frame. The backward flow maps $\mathbf{y}$ back to an
estimated position $\mathbf{x}'$ in the target frame:
\begin{equation}
  \mathbf{y}=\mathbf{x}+\mathbf{f}_o(\mathbf{x}), \qquad
  \mathbf{x}'=\mathbf{y}+\mathbf{b}_o(\mathbf{y}).
  \label{eq:flow_correspondence}
\end{equation}
To express the neighbouring prediction on the target grid, we
bilinearly sample $P_{j_o}$ at the mapped location $\mathbf{y}$:
\begin{equation}
  \tilde{P}_{t,o}(\mathbf{x})=P_{j_o}(\mathbf{y}).
  \label{eq:warp}
\end{equation}

\paragraph{Checking pixel matches across frames.}
Optical flow estimates where the tissue at each target-frame pixel
appears in a neighbouring frame. Occlusions, shifting specular
reflections, and motion across the field-of-view (FOV) boundary can
make these pixel matches unreliable. To check each match, we map the
target pixel $\mathbf{x}$ to location $\mathbf{y}$ in the neighbouring
frame and then back to location $\mathbf{x}'$ in the target frame.
The match passes this forward--backward check if $\mathbf{x}'$ is
sufficiently close to $\mathbf{x}$~\cite{sundaram2010dense}, i.e.,
\begin{equation}
  \lVert\mathbf{x}'-\mathbf{x}\rVert^2
  < \alpha\bigl(\lVert\mathbf{f}_o(\mathbf{x})\rVert^2
              + \lVert\mathbf{b}_o(\mathbf{y})\rVert^2\bigr)+\beta,
  \label{eq:fbcheck}
\end{equation}
where $\alpha$ scales the tolerance with the estimated motion and
$\beta$ sets an absolute tolerance. For $j_o\neq t$, we set
$v_o(\mathbf{x})=1$ if $\mathbf{y}$ lies within the image bounds and
the FOV of $I_{j_o}$ and the correspondence passes
Eq.~\eqref{eq:fbcheck}. Otherwise, we set $v_o(\mathbf{x})=0$.
We use the target-frame probability wherever the correspondence is
invalid or the neighbour index has been clipped to the target:
\begin{equation}
  \hat{P}_{t,o}(\mathbf{x})=
  \begin{cases}
    \tilde{P}_{t,o}(\mathbf{x}),
      & \text{if } j_o\neq t \text{ and } v_o(\mathbf{x})=1,\\
    P_t(\mathbf{x}), & \text{otherwise}.
  \end{cases}
  \label{eq:fallback}
\end{equation}
This substitution gives the target prediction more weight at pixels
with fewer valid correspondences. If every neighbour falls back to
$P_t(\mathbf{x})$, fusion preserves the target probability at that
pixel.

\paragraph{Fusing aligned predictions.}
We average the target probability map and the maps contributed by the
neighbouring offsets, then threshold the result to obtain a candidate
segmentation mask:
\begin{equation}
  \bar{P}_t=
  \frac{P_t+\sum_{o\in\mathcal{O}}\hat{P}_{t,o}}
       {|\mathcal{O}|+1},
  \qquad
  M_t=\mathbbm{1}\bigl[\bar{P}_t>\tau\bigr].
  \label{eq:fusion}
\end{equation}
The connected components of $M_t$
serve as candidate purulent regions for temporal consensus filtering.

\subsection{Temporal Consensus Filtering}
\label{sec:consensus}

A high score in a single frame can still raise the fused probability
above $\tau$. To suppress transient detections, \method{} checks whether
each candidate region overlaps frame-level predictions from nearby
frames. For each offset $o\in\mathcal{O}$, we obtain a neighbouring
mask $N_{j_o}=\mathbbm{1}[P_{j_o}>\tau_s]$, where $\tau_s$ is the
threshold selected on the validation fold for the single-frame model.
We compare the fused regions and neighbouring masks directly in image
coordinates. To allow for small displacements, we dilate each
neighbouring mask using a $(2r+1)\times(2r+1)$ square structuring
element, with the dilation denoted by $D_r$.

For each connected component $B$ of $M_t$, the support count is
\begin{equation}
  s(B)=1+\sum_{o\in\mathcal{O}}
    \mathbbm{1}[j_o\neq t]\,
    \mathbbm{1}\bigl[D_r(N_{j_o})\cap B\neq\emptyset\bigr].
  \label{eq:support}
\end{equation}
Each component starts with one vote because it is present in the
fused mask. An offset contributes an additional vote if its clipped
index differs from the target index and its dilated mask overlaps
$B$. Support is counted per offset, so two offsets that clip to the
same non-target endpoint can each contribute a vote.

Let $\mathcal{C}(M_t)$ be the set of connected components in $M_t$.
The final \method{} mask is the union of components that meet the
minimum support requirement:
\begin{equation}
  M_t^{\mathrm{MEATUS}}
    =\bigcup_{\substack{B\in\mathcal{C}(M_t)\\s(B)\ge k}} B.
  \label{eq:trace}
\end{equation}

The filter retains or removes each
component as a whole, preserving the boundaries of retained regions
from the fused mask.

\section{Experimental Setup}
\label{sec:experiments}

\paragraph{Baselines.}
We apply \method{} to two frozen single-frame segmenters, U-Net and
Swin-T~\cite{unet,swint}. We also compare it with two inference-time
baselines 1) test-time augmentation (TTA), which averages predictions over the
target frame and four flipped or rescaled copies, and 2) Motion-Corrected
Moving Average (MCMA)~\cite{mcma}, which blends the current decoder features
with a flow-aligned running average of past features
(Appendix~\ref{app:baseline_impl}).

\paragraph{Evaluation.}
We use five-fold patient-level cross-validation (three folds for training,
one for validation, one for testing) and pool predictions across the five
test folds. We report 1) region-level sensitivity, counting an annotated region
as detected when the prediction covers at least 50\% of it, 2) Dice, averaged
over keyframes with purulence, 3) pixel-level precision, averaged over
keyframes with a non-empty prediction, and 4) false alarms per minute (FA/min)
on control clips, counting consecutive flagged keyframes as one alarm
(Appendix~\ref{app:eval}). We estimate 95\% confidence intervals (CIs) for
each change from baseline to \method{} with a paired patient-level bootstrap
(Appendix~\ref{app:bootstrap}).

\paragraph{Implementation.}
We fine-tune each segmenter on annotated keyframes with a binary
cross-entropy plus soft Dice loss and then freeze it
(Appendix~\ref{app:implementation}). \method{} uses offsets
$\mathcal{O}=\{-6,-3,3,6\}$, i.e., 0.1 and 0.2~s before and after the
target frame at 30~fps, and a dilation radius of $r=20$ pixels. Additional hyperparameter selection details are presented in Appendix~\ref{sec:protocol}.

\section{Results}
\label{sec:results}
\paragraph{Segmentation and Detection}
As shown in Table~\ref{tab:results}, \method{} achieves the best results on
every metric for both backbones. Its clearest benefit appears on control
clips, where it reduces false alarms by roughly a third (30\% for U-Net and
34\% for Swin-T). This reduction does not come at the expense of detection,
sensitivity, Dice and precision improve as well.

\begin{table}[h]
\centering
\caption{Purulence detection and segmentation across the pooled test
folds. False alarms per minute (FA/min) are measured on control clips.
\textbf{Bold} indicates the best value for each metric within each backbone.}
\label{tab:results}
\setlength{\tabcolsep}{3.5pt}
\begin{tabular}{@{}lcccc@{}}
\toprule
Method & Sensitivity(\%)$\uparrow$ & Dice$\uparrow$ & Precision$\uparrow$
       & \shortstack{FA/min$\downarrow$\\(Control)} \\
\midrule
U-Net              & 66.8 & 0.479 & 0.442 & 7.04 \\
U-Net + TTA        & 69.2 & 0.496 & 0.417 & 10.56 \\
U-Net + MCMA       & 66.9 & 0.480 & 0.445 & 6.74 \\
U-Net + \method{}  & \textbf{69.4} & \textbf{0.501}
                   & \textbf{0.471} & \textbf{4.92} \\
\midrule
Swin-T             & 71.6 & 0.496 & 0.358 & 10.56 \\
Swin-T + TTA       & 71.7 & 0.519 & 0.337 & 11.59 \\
Swin-T + MCMA      & 71.6 & 0.487 & 0.350 & 9.71 \\
Swin-T + \method{} & \textbf{71.9} & \textbf{0.529}
                   & \textbf{0.378} & \textbf{6.98} \\
\bottomrule
\end{tabular}
\end{table}

Other inference-time baselines do not achieve this balance. TTA improves
segmentation but makes the model more prone to false alarms, increasing
FA/min by up to 50\%, likely because aggregating augmented views also
amplifies low-confidence responses. On the other hand, MCMA has a different tradeoff, it
slightly reduces false alarms but brings no meaningful gain in detection or
segmentation. Only \method{} consistently improves both.
This advantage is not specific to the operating point selected on
validation: across a sweep of detection thresholds, U-Net + \method{}
detected more purulent regions than the baseline at most false-alarm
rates (Appendix~\ref{app:froc}).

The benefit holds for both a convolutional and a transformer backbone, and it
is particularly useful for Swin-T, which detects more purulence than U-Net but
raises more false alarms. With \method{}, Swin-T keeps its higher sensitivity
while producing fewer false alarms than the U-Net baseline.

\begin{figure}[h]
  \centering
  \includegraphics[width=\linewidth]{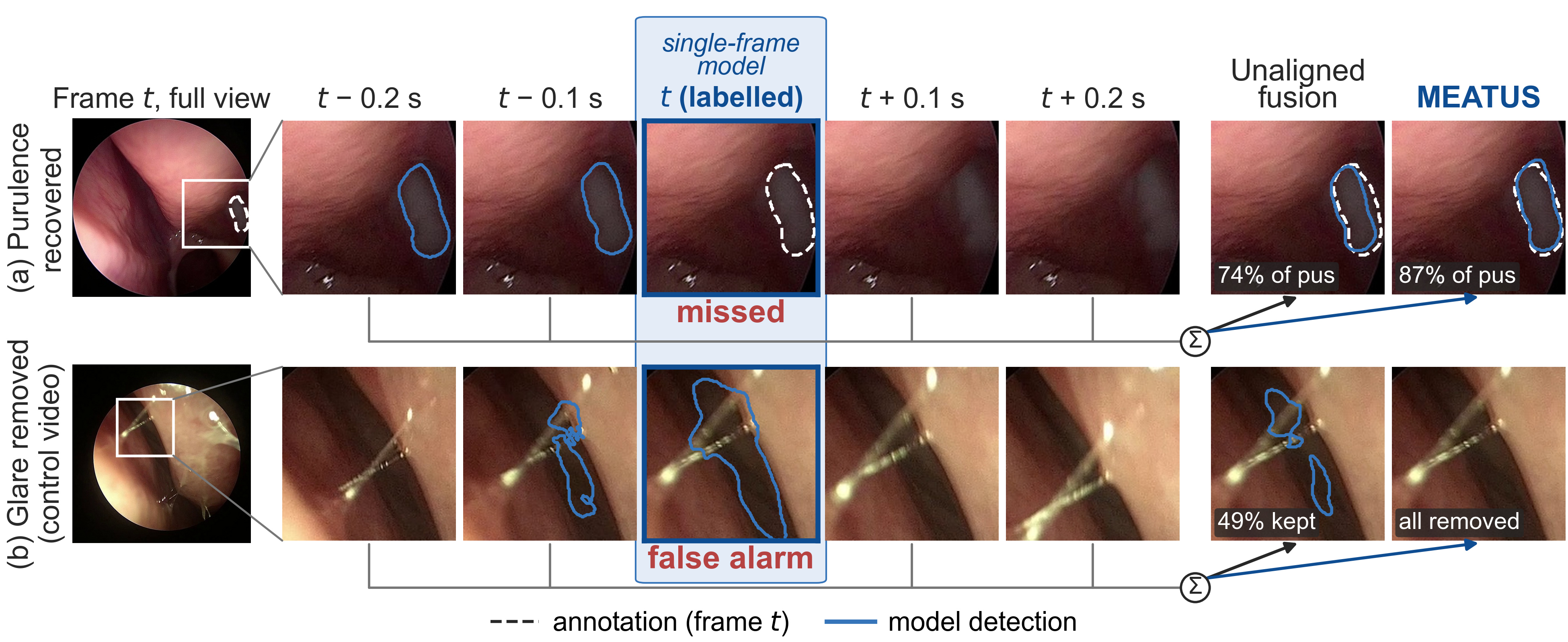}
  \caption{Single-frame predictions, unaligned averaging, and MEATUS on two test clips. (a) MEATUS uses neighbouring frames to recover purulence missed in the labelled frame. (b) Consensus filtering removes a false detection caused by glare.}
  \label{fig:cases}
\end{figure}

\paragraph{Qualitative results.}
In Fig.~\ref{fig:cases}(a), the single-frame model misses purulence visible in its predictions for the two preceding frames. MEATUS recovers 87\% of the annotated region after alignment, compared with 74\% for unaligned averaging. In Fig.~\ref{fig:cases}(b), a glare triggers a false detection in only two of five frames. \method{} removes the false positive because only two of five frames support it, while unaligned averaging retains 49\% of the false-positive region. This illustrates the importance of region-level temporal consensus for suppressing transient false alarms.

\section{Component Ablation}
\label{sec:ablation}
To understand the effect of each component, we evaluate temporal fusion, motion compensation, and consensus filtering using the same frozen U-Net (Table~\ref{tab:ablation}). The first row is the single-frame baseline. The second row applies consensus filtering alone, using neighbouring frames to decide which target-frame detections to retain. The next two rows compare unaligned fusion, which directly averages probability maps from the target frame and its neighbours. Aligned fusion, on the other hand, uses optical flow to align neighbouring maps with the target frame before averaging. The final row applies the consensus filter to regions identified after aligned fusion, which constitutes the full MEATUS framework.

\begin{table}[h]
  \centering
  \small
  \setlength{\tabcolsep}{3pt}
  \caption{Ablation of consensus filtering, temporal fusion, and motion
  compensation using U-Net. \textbf{Bold} indicates the best value for each metric.}
  \label{tab:ablation}
  \begin{tabular}{@{}lccccccc@{}}
    \toprule
    Method & Consensus & Fusion & \shortstack{Motion\\Comp.}
           & Sens.\,(\%)$\uparrow$ & Dice$\uparrow$
           & Prec.$\uparrow$ & FA/min$\downarrow$ \\
    \midrule
    Single-frame U-Net
      & & &
      & 66.8 & 0.479 & 0.442 & 7.04 \\
    Consensus only
      & $\checkmark$ & &
      & 66.5 & 0.473 & 0.460 & 5.25 \\
    Unaligned fusion
      & & $\checkmark$ &
      & 69.3 & 0.467 & 0.366 & 6.80 \\
    Aligned fusion
      & & $\checkmark$ & $\checkmark$
      & \textbf{69.8} & \textbf{0.510} & 0.403 & 6.56 \\
    Unaligned fusion + consensus
      & $\checkmark$ & $\checkmark$ &
      & 68.1 & 0.454 & 0.401 & 5.12 \\
    \method{} (full)
      & $\checkmark$ & $\checkmark$ & $\checkmark$
      & 69.4 & 0.501 & \textbf{0.471} & \textbf{4.92} \\
    \bottomrule
  \end{tabular}
\end{table}

Relative to the single-frame baseline, unaligned fusion detects more annotated regions but reduces Dice from 0.479 to 0.467, indicating poorer overlap with the annotated masks. Aligning the maps before averaging improves both detection and overlap, yielding the highest sensitivity (69.8\%) and Dice (0.510). Consensus filtering alone primarily suppresses false alarms on control clips, reducing them from 7.04 to 5.25 per minute with little change in sensitivity. Adding consensus filtering to unaligned fusion also reduces false alarms, from 6.80 to 5.12 per minute, but lowers sensitivity from 69.3\% to 68.1\% and Dice from 0.467 to 0.454. Applying the filter after aligned fusion reduces false alarms by 25\%, from 6.56 to 4.92 per minute, while sensitivity decreases by only 0.4 percentage points. The full method thus achieves the highest precision (0.471) and lowest false-alarm rate, while retaining gains in both sensitivity and Dice over the single-frame baseline.

We also compared optical-flow alignment with SAM~2 mask propagation using the same frozen U-Net. MEATUS achieved higher Dice and pixel-level precision and fewer FA/min than both SAM~2 variants (Appendix~\ref{app:sam2}).

\section{Conclusion}
\label{sec:conclusion}
We presented \method{}, a training-free framework that uses unlabelled neighbouring views to segment purulence in nasal endoscopy videos. \method{} aligns predictions from a frozen frame-level segmenter to account for endoscope motion and retains candidate regions supported across views. Across both U-Net and Swin-T, this approach improved overlap with annotated purulent regions while reducing false alarms per minute on control clips by roughly one-third. Our ablation showed that motion alignment helped delineate purulence more precisely, while region-level consensus suppressed false detections with little loss in sensitivity. Together, these findings suggest that changes in viewpoint during endoscopy can help a segmenter both recover purulence that is difficult to see in a single frame and distinguish it from transient artefacts, without requiring additional annotations or retraining. Limitations and future work are discussed in Appendix~\ref{app:limitations}.

\clearpage
\bibliographystyle{plainnat}
\bibliography{midl-samplebibliography}

@article{crs1,
  title={European position paper on rhinosinusitis and nasal polyps 2020},
  author={Fokkens, Wytske J and Lund, Valerie J and Hopkins, Claire and Hellings, Peter W and Kern, Robert and Reitsma, Sietze and Toppila-Salmi, Sanna and Bernal-Sprekelsen, Manuel and Mullol, Joaquim and Alobid, Isam and others},
  journal={Rhinology: official organ of the International rhinologic society},
  volume={58},
  number={Suppl 29},
  pages={1--464},
  year={2020},
  publisher={University Hospital Utrecht}
}

@article{crs2,
  title={Clinical practice guideline (update): adult sinusitis},
  author={Rosenfeld, Richard M and Piccirillo, Jay F and Chandrasekhar, Sujana S and Brook, Itzhak and Ashok Kumar, Kaparaboyna and Kramper, Maggie and Orlandi, Richard R and Palmer, James N and Patel, Zara M and Peters, Anju and others},
  journal={Otolaryngology--Head and Neck Surgery},
  volume={152},
  number={2\_suppl},
  pages={S1--S39},
  year={2015},
  publisher={SAGE Publications, Sage CA: Los Angeles, CA}
}

@article{crscost2,
  title={Cost of adult chronic rhinosinusitis: a systematic review},
  author={Smith, Kristine A and Orlandi, Richard R and Rudmik, Luke},
  journal={The Laryngoscope},
  volume={125},
  number={7},
  pages={1547--1556},
  year={2015},
  publisher={Wiley Online Library}
}

@article{population,
  title={Clinical practice guideline: surgical management of chronic rhinosinusitis},
  author={Shin, Jennifer J and Wilson, Meghan and McKenna, Margo and Rosenfeld, Richard and Ammon, Kathryn and Crosby, Dana and Fuchs, Jonathan M and Hensler, Jason Blakeley and Illing, Elisa A and Lam, Kent and others},
  journal={Otolaryngology--Head and Neck Surgery},
  volume={172},
  pages={S1--S47},
  year={2025},
  publisher={Wiley Online Library}
}

@inproceedings{observer1,
  title={Interrater agreement of nasal endoscopy for chronic rhinosinusitis},
  author={Raithatha, Roheen and Anand, Vijay K and Mace, Jess C and Smith, Timothy L and Schaberg, Madeleine R and Nyquist, Gurston G and Hwang, Peter H and Senior, Brent A and Stankiewicz, James A and Tabaee, Abtin},
  booktitle={International forum of allergy \& rhinology},
  volume={2},
  number={2},
  pages={144--150},
  year={2012},
  organization={Wiley Online Library}
}

@inproceedings{observer2,
  title={Interrater agreement of nasal endoscopy in patients with a prior history of endoscopic sinus surgery},
  author={McCoul, Edward D and Smith, Timothy L and Mace, Jess C and Anand, Vijay K and Senior, Brent A and Hwang, Peter H and Stankiewicz, James A and Tabaee, Abtin},
  booktitle={International forum of allergy \& rhinology},
  volume={2},
  number={6},
  pages={453--459},
  year={2012},
  organization={Wiley Online Library}
}

@article{diff_settings,
  title={Associations Between Neighborhood Social Vulnerability and the Distribution of Rhinologists in the United States},
  author={Park, Asher C and Fehrenbach, Milan P and Allawi, Raad H and Pracha, Sherefuddin H and Ayo-Ajibola, Oluwatobiloba and Hur, Kevin},
  journal={Otolaryngology--Head and Neck Surgery},
  year={2026},
  publisher={Wiley Online Library}
}

@inproceedings{related1,
  title={Enhancing nasal endoscopy: Classification, detection, and segmentation of anatomic landmarks using a convolutional neural network},
  author={Ganeshan, Vinayak and Bidwell, Jonathan and Gyawali, Dipesh and Nguyen, Thinh S and Morse, Jonathan and Smith, Madeline P and Barton, Blair M and McCoul, Edward D},
  booktitle={International Forum of Allergy \& Rhinology},
  volume={14},
  number={9},
  pages={1521--1524},
  year={2024},
  organization={Wiley Online Library}
}

@inproceedings{related2,
  title={Real-time augmentation of diagnostic nasal endoscopy video using AI-enabled edge computing},
  author={Bidwell, Jonathan and Gyawali, Dipesh and Morse, Jonathan and Ganeshan, Vinayak and Nguyen, Thinh and McCoul, Edward D},
  booktitle={International Forum of Allergy \& Rhinology},
  volume={15},
  number={2},
  pages={191},
  year={2024}
}

@inproceedings{related3,
  title={Classification and segmentation of mucus morphology using deep learning during diagnostic nasal endoscopy},
  author={Gyawali, Dipesh and Bidwell, Jonathan and Bhatia, Sejal Shyam and Fujiwara, Akio and Mundy, Thomas and Baker, Kayla and Bartolone, Elena and Patel, Dhara and McCoul, Edward D},
  booktitle={International Forum of Allergy \& Rhinology},
  volume={15},
  number={11},
  pages={1293},
  year={2025}
}

@inproceedings{related4,
  title={Machine learning-enhanced clinical decision support for diagnosing sinusitis with nasal endoscopy},
  author={Gyawali, Dipesh and Mundy, Thomas and Hosseini, Majid and Bodaghi, Morteza and Fujiwara, Akio and Bhatia, Sejal Shyam and Baker, Kayla and Bartolone, Elena and Patel, Dhara and Chu, Henry and others},
  booktitle={International Forum of Allergy \& Rhinology},
  volume={16},
  number={2},
  pages={152--161},
  year={2026},
  organization={Wiley Online Library}
}

@article{related5,
  title={AI-Enabled Mucus Segmentation in Nasal Endoscopy with State Space and Attention-Based Modeling},
  author={Gyawali, Dipesh and Bidwell, Jonathan and Karras, Elena and Mundy, Thomas J and Baker, Kayla E and Bartolone, Elena D and Patel, Dhara and Fujiwara, Akio and McCoul, Edward D},
  journal={Laryngoscope Investigative Otolaryngology},
  volume={11},
  number={3},
  pages={e70467},
  year={2026},
  publisher={Wiley Online Library}
}

@inproceedings{flowguide,
  title={Flow-guided feature aggregation for video object detection},
  author={Zhu, Xizhou and Wang, Yujie and Dai, Jifeng and Yuan, Lu and Wei, Yichen},
  booktitle={2017 IEEE International Conference on Computer Vision (ICCV)},
  pages={408--417},
  year={2017},
  organization={IEEE}
}

@inproceedings{hu2024sali,
  title={Sali: Short-term alignment and long-term interaction network for colonoscopy video polyp segmentation},
  author={Hu, Qiang and Yi, Zhenyu and Zhou, Ying and Peng, Fang and Liu, Mei and Li, Qiang and Wang, Zhiwei},
  booktitle={International Conference on Medical Image Computing and Computer-Assisted Intervention},
  pages={531--541},
  year={2024},
  organization={Springer}
}

@inproceedings{ravi2025sam,
  title={Sam 2: Segment anything in images and videos},
  author={Ravi, Nikhila and Gabeur, Valentin and Hu, Yuan-Ting and Hu, Ronghang and Ryali, Chaitanya and Ma, Tengyu and Khedr, Haitham and R{\"a}dle, Roman and Rolland, Chloe and Gustafson, Laura and others},
  booktitle={International Conference on Learning Representations},
  volume={2025},
  pages={28085--28128},
  year={2025}
}

@inproceedings{li2025unsupervised,
  title={Unsupervised Quality Control and Enhancement of Polyp Segmentation in Colonoscopy Videos Using Spatiotemporal Consistency},
  author={Li, Yujia and Zhou, Tao and Wang, Ruixuan and Wang, Shuo and Zhang, Yizhe},
  booktitle={International Conference on Medical Image Computing and Computer-Assisted Intervention},
  pages={605--614},
  year={2025},
  organization={Springer}
}

@article{holzwanger2021benchmarking,
  title={Benchmarking definitions of false-positive alerts during computer-aided polyp detection in colonoscopy},
  author={Holzwanger, Erik A and Bilal, Mohammad and Brown, Jeremy R Glissen and Singh, Shailendra and Becq, Aymeric and Ernest-Suarez, Kenneth and Berzin, Tyler M},
  journal={Endoscopy},
  volume={53},
  number={09},
  pages={937--940},
  year={2021},
  publisher={Georg Thieme Verlag KG}
}

@article{okumura2024evaluating,
  title={Evaluating false-positive detection in a computer-aided detection system for colonoscopy},
  author={Okumura, Taishi and Imai, Kenichiro and Misawa, Masashi and Kudo, Shin-ei and Hotta, Kinichi and Ito, Sayo and Kishida, Yoshihiro and Takada, Kazunori and Kawata, Noboru and Maeda, Yuki and others},
  journal={Journal of Gastroenterology and Hepatology},
  volume={39},
  number={5},
  pages={927--934},
  year={2024},
  publisher={Wiley Online Library}
}

@inproceedings{unet,
  title={U-net: Convolutional networks for biomedical image segmentation},
  author={Ronneberger, Olaf and Fischer, Philipp and Brox, Thomas},
  booktitle={International Conference on Medical image computing and computer-assisted intervention},
  pages={234--241},
  year={2015},
  organization={Springer}
}

@inproceedings{swint,
  title={Swin transformer: Hierarchical vision transformer using shifted windows},
  author={Liu, Ze and Lin, Yutong and Cao, Yue and Hu, Han and Wei, Yixuan and Zhang, Zheng and Lin, Stephen and Guo, Baining},
  booktitle={2021 IEEE/CVF international conference on computer vision (ICCV)},
  pages={9992--10002},
  year={2021},
  organization={Ieee}
}

@inproceedings{dis,
  title={Fast optical flow using dense inverse search},
  author={Kroeger, Till and Timofte, Radu and Dai, Dengxin and Van Gool, Luc},
  booktitle={European conference on computer vision},
  pages={471--488},
  year={2016},
  organization={Springer}
}

@article{mcma,
  title={Motion-Corrected Moving Average: Including Post-Hoc Temporal Information for Improved Video Segmentation},
  author={Mendel, Robert and Rueckert, Tobias and Wilhelm, Dirk and Rueckert, Daniel and Palm, Christoph},
  journal={arXiv preprint arXiv:2403.03120},
  year={2024}
}

@article{orlandi2021icar,
  title   = {International consensus statement on allergy and rhinology:
             rhinosinusitis 2021},
  author  = {Orlandi, Richard R. and Kingdom, Todd T. and Smith, Timothy L. and
             Bleier, Benjamin and DeConde, Adam and Luong, Amber U. and
             Poetker, David M. and Soler, Zachary and Welch, Kevin C. and
             Wise, Sarah K. and others},
  journal = {International Forum of Allergy \& Rhinology},
  volume  = {11},
  number  = {3},
  pages   = {213--739},
  year    = {2021},
  doi     = {10.1002/alr.22741}
}

@article{lund1997staging,
  title   = {Staging for rhinosinusitis},
  author  = {Lund, Valerie J. and Kennedy, David W.},
  journal = {Otolaryngology--Head and Neck Surgery},
  volume  = {117},
  number  = {3 Pt 2},
  pages   = {S35--S40},
  year    = {1997}
}

@article{psaltis2014modification,
  title   = {Modification of the {Lund-Kennedy} endoscopic scoring system
             improves its reliability and correlation with patient-reported
             outcome measures},
  author  = {Psaltis, Alkis J. and Li, Gang and Vaezeafshar, Reza and
             Cho, Kyu-Sup and Hwang, Peter H.},
  journal = {The Laryngoscope},
  volume  = {124},
  number  = {10},
  pages   = {2216--2223},
  year    = {2014},
  doi     = {10.1002/lary.24654}
}

@inproceedings{sundaram2010dense,
  title={Dense point trajectories by gpu-accelerated large displacement optical flow},
  author={Sundaram, Narayanan and Brox, Thomas and Keutzer, Kurt},
  booktitle={European conference on computer vision},
  pages={438--451},
  year={2010},
  organization={Springer}
}

\clearpage
\appendix
\section{CRS and Nasal Endoscopy Primer}
\label{app:primer}

\paragraph{Chronic rhinosinusitis.}
Rhinosinusitis is inflammation of the nasal cavity and paranasal sinuses. It
is classified as chronic when symptoms persist for at least 12 weeks without
complete resolution~\cite{crs1,crs2}. Diagnosis
requires both symptoms and objective evidence of inflammation. The European
Position Paper on Rhinosinusitis and Nasal Polyps (EPOS) requires two or more
symptoms, one of which must be nasal blockage or nasal discharge; the others
may include facial pain or pressure and reduced or lost sense of smell.
Objective evidence comes either from nasal endoscopy, which may show nasal
polyps, mucopurulent discharge, or oedema primarily in the middle meatus, or
from computed tomography showing mucosal changes in the ostiomeatal complex
or sinuses~\cite{crs1}. The American Academy of
Otolaryngology--Head and Neck Surgery guideline uses similar criteria and
lists purulent (not clear) mucus or oedema in the middle meatus or anterior
ethmoid region among the findings that document
inflammation~\cite{crs2}. Patients with established CRS can
also experience acute exacerbations, defined as a sudden worsening of
symptoms that returns to baseline after treatment~\cite{orlandi2021icar}.

\paragraph{Nasal endoscopy.}
Nasal endoscopy is an office-based examination in which an endoscope is
passed through the nostril, usually after topical decongestion, to view the
nasal cavity. The examiner typically inspects the floor of the nose and the
inferior turbinate, the nasopharynx, and the middle turbinate and middle
meatus. The maxillary, frontal, and anterior ethmoid sinuses drain into the
middle meatus through the ostiomeatal complex, which is why diagnostic
criteria specify discharge and oedema primarily in this
region~\cite{crs1}. In our dataset, each clip covers one nasal
side.

\paragraph{Endoscopic scoring and purulence.}
Endoscopic findings are commonly summarised with the Lund--Kennedy score,
which grades polyps, oedema, discharge, scarring, and crusting from 0 to 2
on each side~\cite{lund1997staging}. Its discharge item distinguishes no
discharge (0), clear, thin discharge (1), and thick, purulent discharge (2).
The modified Lund--Kennedy score retains polyps, oedema, and discharge but
drops scarring and crusting, which improves its inter-rater
reliability~\cite{psaltis2014modification}. Purulence thus corresponds to
the most severe discharge grade: thick, cloudy, or discoloured secretions,
in contrast to the thin, clear mucus that normally coats the mucosa.

\paragraph{Why purulence is difficult to recognise.}
Purulence can be difficult to recognise for clinicians and algorithms alike.
Small amounts may lie deep in the middle meatus and be visible only from
certain viewing angles, and thin or partly cleared secretions can resemble
normal mucus. Endoscopic video adds specular reflections from moist mucosa,
lens fogging and smearing, blood, and rapid camera motion, and the image
occupies only a circular field of view. Agreement between observers on
endoscopic findings is imperfect~\cite{observer1,observer2}. These
properties motivate the design of \method{}: a region that is ambiguous in
one frame may be clearer in a neighbouring view, whereas a reflection that
mimics purulence usually appears in only a few frames.

\clearpage
\section{Implementation and Training Details}
\label{app:implementation}
\subsection{Frame Level Segmentation}
\paragraph{Input and prediction.}
We fine-tune two frame-level segmenters on annotated
keyframes, one with an SE-ResNeXt50 encoder and one with a Swin-T
encoder. We centre each RGB frame (width 896, height 504) on a black
canvas of width 896 and height 832 and normalise each channel using
the ImageNet mean and standard deviation. 

\paragraph{Training objective.}
Let $\Omega_t$ denote the pixels inside the field of view of annotated
keyframe $t$, and let $Y_t(\mathbf{x})\in\{0,1\}$ denote its reference
mask. We minimise the sum of binary cross-entropy and soft Dice losses,
\begin{equation}
  \mathcal{L}
  = \mathcal{L}_{\mathrm{BCE}} + \mathcal{L}_{\mathrm{Dice}}.
\end{equation}
Both terms use only pixels in $\Omega_t$, so padding and pixels outside
the circular field of view do not contribute to training. The
cross-entropy term supervises the probability assigned to each pixel.
The soft Dice term measures overlap using
$\sum_{\mathbf{x}\in\Omega_t} P_t(\mathbf{x})Y_t(\mathbf{x})$ as the
soft intersection, allowing small purulent regions to contribute
directly to the objective. Details of the optimization settings are presented in Table \ref{tab:train}.

We then freeze each
fold's checkpoint and reuse it across all inference methods. At inference, we run the
segmenter in \texttt{bfloat16} and crop its output to the original
frame extent. The resulting map $P_t(\mathbf{x})$ gives the predicted
purulence probability at pixel $\mathbf{x}$ in frame $t$.

\begin{table}[h]
\centering
\small
\caption{Optimisation settings for both frame-level segmenters across all five folds.}
\label{tab:train}
\begin{tabular}{@{}ll@{}}
\toprule
\textbf{Setting} & \textbf{Value} \\
\midrule
Training objective & Binary cross-entropy + soft Dice \\
Optimiser          & AdamW \\
Peak learning rate & $3\times10^{-4}$ \\
Weight decay       & $10^{-4}$ \\
Schedule           & 10\% warm-up, then cosine decay \\
Training steps     & 7{,}500 \\
Batch size         & 2 \\
Gradient norm clip & 5 \\
Precision          & \texttt{bfloat16} \\
\bottomrule
\end{tabular}
\end{table}

\subsection{\method{}}
\label{app:temporal_impl}

\paragraph{Frame sampling.}
For a target frame $t$ in a clip of $T$ frames, we
select four neighbouring frames using
\begin{equation}
  \mathcal{O}=\{-6,-3,3,6\}, \qquad
  j_o=\min\{T,\max\{1,t+o\}\}, \quad o\in\mathcal{O}.
\end{equation}
We apply these offsets to the original 30~fps video.

\paragraph{Optical flow and pixel validity.}
We compute dense optical flow on greyscale frames at $896\times504$
pixels using OpenCV DIS~\cite{dis} with the medium preset.  We set
$\alpha=0.05$ and $\beta=2.0~\mathrm{px}^2$ in
Eq.~\eqref{eq:fbcheck}. We use bilinear interpolation to sample the
neighbouring probability map and nearest-neighbour interpolation to
sample its binary field-of-view mask.

\paragraph{Probability fusion.}
Let $\mathcal{V}_t(\mathbf{x})$ contain the offsets for which
$j_o\neq t$ and the correspondence at $\mathbf{x}$ is valid.
Each remaining offset contributes the target probability at that
pixel. With four neighbouring offsets, the fused probability is
\begin{equation}
  \bar{P}_t(\mathbf{x})
  = \frac{1}{5}\left[
      \bigl(5-|\mathcal{V}_t(\mathbf{x})|\bigr)P_t(\mathbf{x})
      + \sum_{o\in\mathcal{V}_t(\mathbf{x})}
        P_{j_o}\!\left(\mathbf{x}+\mathbf{f}_o(\mathbf{x})\right)
    \right].
\end{equation}
The target therefore receives weight $1/5$ when all four matches are
valid and retains its original prediction when all four fail. We
threshold $\bar{P}_t$ at the validation-selected fusion threshold
$\tau$ and treat each connected component as a candidate region.

\paragraph{Region-level consensus.}
For each neighbour, we threshold its frame-level probability map at
the single-frame threshold $\tau_s$ to obtain a binary mask $N_{j_o}$.
We compare masks directly in image coordinates and dilate each
neighbouring mask with a $41\times41$ square structuring element
(radius $r=20$ pixels) to allow for displacement. For a candidate
region $B$, the support count is
\begin{equation}
  s(B)=1+
  \sum_{\substack{o\in\mathcal{O}\\j_o\neq t}}
  \mathbf{1}\!\left[B\cap D_{20}(N_{j_o})\neq\emptyset\right],
\end{equation}
where $D_{20}$ denotes dilation. The initial vote comes from the
candidate's presence in the fused mask. Each neighbouring offset
adds one vote if its dilated mask overlaps the candidate. Votes are
counted per offset, so two offsets clipped to the same non-target
frame can both contribute. With $\tau$ fixed, we select the minimum
support $k\in\{1,\ldots,5\}$ on the validation fold and retain each
component satisfying $s(B)\geq k$ with its fused boundaries intact.

\subsection{Inference-time baselines}
\label{app:baseline_impl}

\paragraph{MCMA baseline}
\label{app:mcma}

We reimplemented MCMA~\cite{mcma} using the same frozen frame-level
segmenters as \method{}. In both models, we applied the moving average
at one-quarter input resolution, immediately after the decoder
concatenates its upsampled features with the encoder skip features.
The resulting feature map has 384 channels for the SE-ResNeXt50 model
and 224 channels for the Swin-T model.

Let $\mathbf{f}_t$ denote this feature map at frame $t$ and
$\tilde{\mathbf{f}}_t$ its motion-corrected running average.
We initialised the average with the first frame of each clip,
$\tilde{\mathbf{f}}_0 = \mathbf{f}_0$, and updated it at each
subsequent frame as
\begin{equation}
  \tilde{\mathbf{f}}_t
  = \alpha\,\mathbf{f}_t
  + (1-\alpha)\,
    \mathcal{W}\!\left(
      \tilde{\mathbf{f}}_{t-1},\,\lambda F_{t\to t-1}
    \right).
\end{equation}
Here, $F_{t\to t-1}$ is the DIS optical flow from the current frame to
the previous frame. We resized the flow field to the feature grid and
expressed its displacements in feature-grid pixels.

The bilinear warp $\mathcal{W}$ samples the previous running average at each
current-frame position displaced by $\lambda F_{t\to t-1}$. We used the
published flow scale $\lambda=2$~\cite{mcma} and performed the warp without a
forward-backward consistency check.

The remaining decoder layers and segmentation head used
$\tilde{\mathbf{f}}_t$ to predict the mask for frame $t$. In the
SE-ResNeXt50 model, the subsequent half-resolution skip connection
used features from the current frame. We updated the average at the
native frame rate (30\,fps) using only the current and preceding frames,
and evaluated predictions at the labelled keyframes.

For each fold, we jointly selected the current-frame weight
$\alpha \in \{0.1, 0.2, \ldots, 0.9\}$ and the segmentation probability
threshold on the validation set using the same $F_2$ criterion as for
the other methods. We fixed both values for evaluation on the held-out
test fold.

\paragraph{Test-time augmentation.}
We apply the segmenter to the original target frame, its horizontal
flip, its vertical flip, its combined horizontal and vertical flip,
and a copy downscaled by a factor of 0.9. We use area interpolation to
resize the downscaled input to $806\times454$ and centre it on the
same black canvas. We undo the flips on the corresponding probability
maps. For the downscaled input, we crop the output to $806\times454$
and resize it to $896\times504$ using bilinear interpolation. We
average the five maps with equal weights and threshold the resulting
map.

\clearpage
\section{Evaluation Protocol}
\label{app:eval}

\paragraph{Patient-level cross-validation.}
We used five-fold cross-validation and kept all clips from each patient in the same fold. In round $r$, we held out fold $r$ for testing, used the next fold cyclically for
validation, and trained a new frame-level model on the remaining three folds. Each patient
therefore contributed to exactly one test fold. Table~\ref{tab:folds} reports the
composition of each fold.

\begin{table}[h]
  \centering
  \small
  \caption{Patient and clip distribution across the five folds. Positive
  keyframes contain annotated purulence. The control patient column counts
  control-only patients.}
  \label{tab:folds}
  \begin{tabular}{@{}c rrrr rrr@{}}
    \toprule
    & \multicolumn{4}{c}{Purulence} & \multicolumn{3}{c}{Control} \\
    \cmidrule(lr){2-5} \cmidrule(lr){6-8}
    Fold & Patients & Clips & Keyframes & Positive
         & Patients & Clips & Duration (min) \\
    \midrule
    1 &  9 & 11 &   508 &   405 &  9 & 20 &  3.65 \\
    2 &  8 & 11 &   506 &   317 &  9 & 16 &  3.49 \\
    3 &  8 &  8 &   481 &   309 &  9 & 19 &  3.17 \\
    4 &  8 & 14 &   469 &   377 &  9 & 17 &  3.23 \\
    5 &  8 & 11 &   535 &   372 &  9 & 15 &  2.93 \\
    \midrule
    Total & 41 & 55 & 2{,}499 & 1{,}780 & 45 & 87 & 16.47 \\
    \bottomrule
  \end{tabular}
\end{table}

\subsection{Evaluation Metrics}

We evaluated predictions at keyframes sampled at 4~fps and restricted all pixel counts
to the FOV. We evaluate the methods on four metrics. Let $\hat{Y}$ and $Y$ denote the predicted and reference purulence masks
for a keyframe, respectively.

\begin{itemize}
\item \emph{Region Sensitivity: }We define a reference region as a 4-connected component of the ground-truth
mask $Y$ that occupies at least 0.01\% of the field of view. We count a
reference region as detected when the predicted mask $\hat{Y}$ covers at
least 50\% of its pixels. Region-level sensitivity is the proportion of
all reference regions detected.

\item \emph{Dice.}
For each keyframe with annotated purulence ($|Y|>0$), we compute the
Dice score as $2|\hat{Y}\cap Y|/(|\hat{Y}|+|Y|)$. We report the mean
across these keyframes, assigning a score of zero to empty predictions.

\item \emph{Pixel-level precision.}
For each keyframe with a nonempty prediction ($|\hat{Y}|>0$), we compute
the fraction of predicted purulence pixels that overlap the reference
mask, $|\hat{Y}\cap Y|/|\hat{Y}|$. We report the mean across these
keyframes. A prediction on a keyframe with no annotated purulence
receives a score of zero, regardless of whether the keyframe comes
from a control clip or a purulence clip.

\item \emph{False alarms per minute.}
We flag a control keyframe when the predicted purulence mask covers at
least $A\%$ of the field of view. Within each control clip, we count
each uninterrupted sequence of flagged keyframes as one false alarm.
We report the total number of false alarms divided by the combined
duration of all control clips (16.47~min).

\end{itemize}

\section{Hyperparameter Selection}
\label{sec:protocol}
\paragraph{Parameter selection.}
In each round of cross validation, we selected the model checkpoint and operating parameters on the validation
fold and fixed them before evaluating the test fold.

\begin{itemize}
    \item \emph{Model checkpoint.}
  We trained each model for 7{,}500 steps and evaluated it on the
  validation fold every 300 steps (25 evaluations) at a probability
  threshold of 0.5. We retained the checkpoint with the highest harmonic
  mean of region-level sensitivity and pixel-level precision.

  \item \emph{Probability thresholds.}
  For each method, we searched thresholds in
  
  $\{0.02, 0.05, 0.10, 0.15, \ldots, 0.85\}$ and selected the value that maximised
  $F_2 = 5PR/(4P+R)$, where $P$ and $R$ denote mean pixel-level precision and recall
  on the validation fold. For \method{}, we used the threshold selected for the
  frame-level model as the support threshold $\tau_s$. We selected the fused-map
  threshold $\tau$ by evaluating the fused predictions before consensus filtering.

  \item \emph{Consensus level.}
  With $\tau_s$ and $\tau$ fixed, we selected the minimum number of supporting frames
  $k \in \{1,\ldots,5\}$ that maximised validation $F_2$.

  \item \emph{Alarm area threshold.}
  We selected one area threshold $A$ per round using the frame-level model and applied
  it to all methods in that round. To select $A$, we classified a validation clip as
  purulent if at least $N$ keyframes each had a predicted purulence area of at least
  $A\%$ of the field of view (FOV). We selected the pair $(A,N)$ that maximised the
  sum of clip-level sensitivity and specificity over
  $A \in \{0.1, 0.25, 0.5, 1, 2\}$ and $N \in \{1,2,3,5\}$. Only $A$ enters the
  false-alarm metric defined in Appendix~\ref{app:eval}.

  \item \emph{Fixed settings.}
  We fixed the neighbour offsets ($\pm3$ and $\pm6$ frames), dilation (20 pixels),
  optical-flow algorithm (DIS with the OpenCV medium preset), and forward--backward
  consistency parameters across all rounds. These settings were specified independently
  of validation performance.
\end{itemize}

Table \ref{tab:fold_params} details the selected parameters for \method{}.
\begin{table}[h]
  \centering
  \small
  \caption{Parameters selected on the validation data for each fold.
  The thresholds $\tau_s$ and $\tau$ apply to the single-frame and fused
  probability maps, respectively. $k$ is the minimum number of consensus
  votes, and $A$ is the minimum percentage of the field of view flagged
  for a control keyframe to count toward a false alarm.}
  \label{tab:fold_params}
  \begin{tabular}{@{}ccccc@{}}
    \toprule
    Fold & $\tau_s$ & $\tau$ & $k$ & $A$ (\%) \\
    \midrule
    1 & 0.02 & 0.05 & 3 & 2.0 \\
    2 & 0.05 & 0.10 & 3 & 0.1 \\
    3 & 0.10 & 0.15 & 3 & 0.1 \\
    4 & 0.02 & 0.02 & 3 & 0.1 \\
    5 & 0.02 & 0.02 & 3 & 2.0 \\
    \bottomrule
  \end{tabular}
\end{table}

\section{Additional Experiments}
\label{app:bootstrap}
\subsection{Patient-level bootstrap confidence intervals}
We used a paired patient-level bootstrap to estimate uncertainty in the
change in performance from each frame-level baseline to \method{}. We
pooled the held-out predictions from all five test folds. For each of
1{,}000 bootstrap replicates, we sampled 86 patients with replacement
and included all clips and keyframes from each selected patient. When a
patient was sampled more than once, their data contributed once per
draw. Sampling at the patient level kept frames from the same clip
together and accounted for patients who contributed multiple clips.

Within each replicate, we evaluated the frame-level baseline and
\method{} on the same patient sample using the metric definitions in
Appendix~\ref{app:eval}. For region-level sensitivity, Dice, and
pixel-level precision, we subtracted the baseline score from the
\method{} score. For false alarms per minute, we computed the
percentage change relative to the baseline rate on control clips.
We took the 2.5th and 97.5th percentiles of the 1{,}000 paired changes
as the bounds of the 95\% confidence interval (CI). The point estimates
in Table~\ref{tab:paired_bootstrap} use the full cohort of 86 patients.

\begin{table}[h]
  \centering
  \small
  \setlength{\tabcolsep}{5pt}
  \caption{Changes from each frame-level baseline to \method{}, with 95\% confidence intervals}
  \label{tab:paired_bootstrap}
  \begin{tabular}{@{}lrrrc@{}}
    \toprule
    Metric & Frame-level & \method{} & $\Delta$ & 95\% CI for $ \Delta$ \\
    \midrule
    \multicolumn{5}{@{}l}{\textbf{U-Net}} \\
    Region sensitivity (\%)
      & 66.8  & 69.4  & $+2.6$ pp  & $[+1.7,\,+3.6]$ pp \\
    Dice
      & 0.479 & 0.501 & $+0.022$   & $[+0.013,\,+0.032]$ \\
    Pixel-level precision
  & 0.442 & 0.471 & $+0.029$ & $[+0.017,\,+0.040]$ \\
    False alarms/min
      & 7.04  & 4.92  & $-30.1\%$  & $[-39\%,\,-20\%]$ \\
    \midrule
    \multicolumn{5}{@{}l}{\textbf{Swin-T}} \\
    Region sensitivity (\%)
  & 71.6 & 71.9 & $+0.3$ pp  & $[-0.7,\,+1.5]$ pp \\
    Dice
      & 0.496 & 0.529 & $+0.033$   & $[+0.024,\,+0.043]$ \\
    Pixel-level precision
      & 0.358 & 0.378 & $+0.020$   & $[+0.010,\,+0.031]$ \\
    False alarms/min
      & 10.56 & 6.98  & $-33.9\%$  & $[-44\%,\,-23\%]$ \\
    \bottomrule
  \end{tabular}
\end{table}

Across both backbones, \method{} improved overlap with annotated
purulence and reduced false alarms on control clips. The 95\% CIs
for Dice were entirely above zero, and those for the relative change
in false alarms per minute were entirely below zero. 

Pixel-level precision also improved for both backbones. Region-level
sensitivity increased with U-Net (+2.6 pp, 95\% CI [+1.7, +3.6]),
whereas the change with Swin-T was small and its CI included zero
(+0.3 pp, [$-$0.7, +1.5]).

\subsection{Free-response analysis}
\label{app:froc}
\begin{figure}[h]
  \centering
  \includegraphics[width=\linewidth]{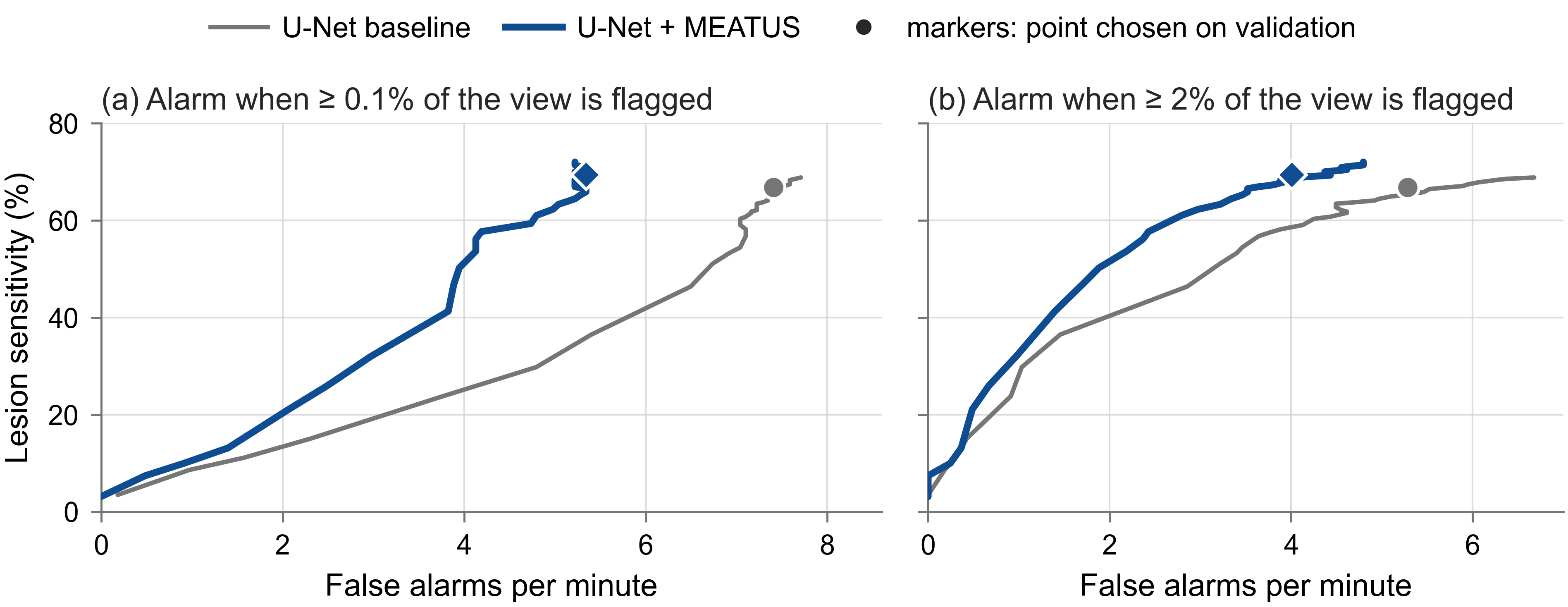}
  \caption{Free-response curves for the U-Net baseline and U-Net + \method{}, pooled over the five test folds. Each curve sweeps the detection threshold. False alarms
  are counted on control clips, with an alarm raised when at least
  (a)~0.1\% or (b)~2\% of the field of view is flagged. Markers show
  the operating points selected on validation.}
  \label{fig:froc}
\end{figure}

To check that the improvement from \method{} does not depend on the
operating point selected on validation, we swept the detection
threshold over 36 values in $[1/255, 254/255]$. We then plotted
region-level sensitivity against false alarms per minute
(Fig.~\ref{fig:froc}). For the U-Net baseline (SE-ResNeXt50 encoder),
we swept the threshold on its probability map. For \method{}, we swept
the fused-map threshold $\tau$ and kept $\tau_s$ and $k$ at each fold's
validation choice. Results were pooled over all 86 test patients, using
the metrics in Appendix~\ref{app:eval}. Annotated regions smaller
than 0.01\% of the field of view were ignored. A control keyframe raises
an alarm when at least a fraction $A$ of the field of view is flagged,
so the false-alarm count depends on $A$. We therefore show the smallest
($A = 0.1\%$) and largest ($A = 2\%$) values selected on validation.

For both values of $A$, the \method{} curve lay above the baseline over
most of the operating range. At 4 false alarms per minute, \method{}
detected 50.2\% of annotated regions, compared with 23.8\% for the
baseline at $A = 0.1\%$, and 68.6\% compared with 58.2\% at $A = 2\%$. The markers' false-alarm rates differ from Table~\ref{tab:results}, where each fold used its own $A$.

These results show that the improvement from \method{} does not depend
on the operating point selected on validation. At most false-alarm
rates, it detected more purulent regions than the baseline.

\subsection{Comparison with SAM~2 propagation}
\label{app:sam2}
To test whether a learned video segmentation model aligns neighbouring
predictions better than optical flow, we replaced the flow-based alignment
in \method{} with SAM~2.1 mask propagation~\cite{ravi2025sam}. Everything
else stayed the same: the frozen frame-level U-Net with an SE-ResNeXt50
encoder, the five input frames ($t$, $t\pm3$, $t\pm6$), and the procedure
for selecting thresholds. We used the public SAM~2.1 Hiera-B+ checkpoint
(\texttt{sam2.1\_hiera\_base\_plus}) without fine-tuning. Frames were
resized to the model's input resolution of $1024\times1024$.

Each neighbouring frame's binarised prediction $N_{t+o}$ (threshold
$\tau_s$), with $o \in \{\pm3, \pm6\}$, was given to SAM~2 as a mask prompt
on its own frame. Each neighbour was a separate SAM~2 object, and no point
or box prompts were used. Past neighbours were propagated forward over the
three-frame sequence $(t-6, t-3, t)$, and future neighbours backward over
$(t+6, t+3, t)$. For each object, we kept SAM~2's probability map at
frame~$t$. A neighbour with an empty mask was not prompted and contributed
an all-zero map. If both neighbours on one side were empty, SAM~2 was not
run for that side.As in \method{}, out-of-range neighbour indices were clipped to the
nearest clip endpoint, and a neighbour clipped onto frame~$t$
contributed $P_t$.

The four propagated maps took the place of the flow-aligned maps, and the
fused map was the mean of $P_t$ and these four maps. SAM~2 has no
counterpart to the consistency check in \method{}, so no pixels fell back
to $P_t$. For the SAM~2 + consensus variant, the region-level consensus
rule of \method{} was applied unchanged to the thresholded fused map. As
for all other methods, the threshold on the fused map was chosen on each
validation fold by maximising $F_2$ over the same grid (selected values
0.20--0.35 across folds). For the consensus variant, $k$ was then chosen by
the same criterion ($k = 3$ in all folds). False alarms were counted with
the same area criterion $A$ as for all other methods.

\begin{table}[h]
  \centering
  \small
  \setlength{\tabcolsep}{4pt}
  \caption{Temporal fusion with SAM~2 propagation compared with \method{}. Best values are in \textbf{bold}.}
  \label{tab:sam2_comparison}
  \begin{tabular}{@{}lrrrr@{}}
    \toprule
    Method & Sens.\,(\%)$\uparrow$ & Dice$\uparrow$
           & Prec.$\uparrow$ & FA/min$\downarrow$ \\
    \midrule
    Single-frame U-Net       & 66.8 & 0.479 & 0.442 & 7.04 \\
    SAM~2 fusion             & \textbf{69.5} & 0.482 & 0.414 & 5.22 \\
    SAM~2 fusion + consensus & 69.1 & 0.480 & 0.421 & 5.11 \\
    \method{}                & 69.4 & \textbf{0.501} & \textbf{0.471} & \textbf{4.92} \\
    \bottomrule
  \end{tabular}
\end{table}

\paragraph{Results.}
Compared with the single-frame U-Net, both SAM~2 variants had higher
sensitivity and fewer false alarms but lower pixel-level precision
(Table~\ref{tab:sam2_comparison}). SAM~2 fusion raised sensitivity from
66.8\% to 69.5\% and cut false alarms from 7.04 to 5.22 per minute.
However, precision fell from 0.442 to 0.414, and Dice barely changed
(0.482 vs.\ 0.479). Adding consensus filtering lowered false alarms only
slightly further, to 5.11 per minute, and reduced sensitivity a little, to
69.1\%. \method{}'s sensitivity was within 0.1 percentage points of SAM~2
fusion (69.4\% vs.\ 69.5\%). It also had the highest Dice (0.501), the
highest precision (0.471), and the lowest false-alarm rate (4.92 per
minute). With the frame-level predictions held fixed, replacing flow
alignment with SAM~2 propagation therefore gave no benefit beyond a
0.1-point difference in sensitivity.

\section{Limitations and Future Work}
\label{app:limitations}

\paragraph{Limitations.}
We evaluated \method{} on retrospectively collected nasal endoscopy videos
from a single rhinology clinic. Its performance across institutions and
endoscope systems therefore remains uncertain. We also evaluated only two
frame-level segmenters, U-Net and Swin-T, which limits the conclusions
we can draw about how refinement depends on the underlying architecture.

\paragraph{Future work.}
We will evaluate \method{} on videos acquired at multiple centres using
different endoscope systems and extend the comparison to large pretrained
segmentation models. A reader study will assess whether displaying the
refined masks helps clinicians identify purulence during endoscopic
assessment of suspected CRS exacerbations.

\end{document}